\documentclass[journal]{IEEEtran}
\usepackage{cite}

\usepackage{amsfonts}
\usepackage{array}
\usepackage{url}
\usepackage{amsmath}
\usepackage{amssymb}
\usepackage{color}
\usepackage{multirow}
\usepackage{booktabs}
\usepackage{dblfloatfix}
\usepackage{algorithm}
\usepackage{algorithmic}

\ifCLASSINFOpdf
   \usepackage[pdftex]{graphicx}
   \graphicspath{{./}{figures/}{../pdf/}{../jpeg/}}
   \DeclareGraphicsExtensions{.pdf,.jpeg,.png}
\else
   \usepackage[dvips]{graphicx}
   \graphicspath{{./}{figures/}{../eps/}}
   \DeclareGraphicsExtensions{.eps}
\fi

\ifCLASSOPTIONcompsoc
  \usepackage[caption=false,font=normalsize,labelfont=sf,textfont=sf]{subfig}
\else
  \usepackage[caption=false,font=footnotesize]{subfig}
\fi

\begin{document}
\raggedbottom
\bstctlcite{IEEEexample:BSTcontrol}

\title{F$^{2}$DFNet: Frequency Feature Decomposition and Fusion Network With Differential Feature Enhancement for Optical--SAR Oriented Object Detection}

\author{Guohui~Zhang\textsuperscript{+}, Wencong~Wu\textsuperscript{+}, Hengyi~Sun, Qingsen~Yan, and Xiuwei~Zhang%
\thanks{This research is supported in part by the National Key Research and Development Program of China (2024YFE0213600), National Natural Science Foundation of China (62476220), Guangdong Basic and Applied Basic Research Foundation (2024A1515030186), and Natural Science Basic Research Program of Shaanxi (2024JC-DXWT-07, 2024JC-YBQN-0719). \textit{(The superscript ``+'' indicates that Guohui Zhang and Wencong Wu are co-first authors.)} \textit{(Corresponding author: Xiuwei Zhang.)}}%

\thanks{Guohui Zhang, Wencong Wu, Qingsen Yan, and Xiuwei Zhang are with the School of Computer Science, the Shaanxi Provincial Key Laboratory of Speech and Image Information Processing, and the National Engineering Laboratory for Integrated Aerospace-Ground-Ocean Big Data Application Technology, Northwestern Polytechnical University, Xi'an 710072, China (e-mail: guohuizhang@mail.nwpu.edu.cn; wencongwu@mail.nwpu.edu.cn; qingsenyan@nwpu.edu.cn; xwzhang@nwpu.edu.cn).%
\par Hengyi Sun is with the School of Computer Science, Northwestern Polytechnical University, and Xi'an ASN Technology Group Co., Ltd., Xi'an, China (e-mail: sunnyfly2@126.com).}%
}
\markboth{IEEE Transactions on Geoscience and Remote Sensing}%
{Zhang \MakeLowercase{\textit{et al.}}: F$^{2}$DFNet for Optical--SAR Oriented Object Detection}
\maketitle

\begin{abstract}
Optical--SAR oriented object detection aims to leverage complementary optical appearance and SAR scattering cues to improve object classification and localization accuracy. Despite advances in cross-modal feature interaction, existing methods still face challenges in exploiting cross-modal feature differences and modeling the different spatial-variation characteristics of multimodal features. To address these challenges, we propose a frequency feature decomposition and fusion network with differential feature enhancement (F$^{2}$DFNet) for optical--SAR oriented object detection, which consists of a differential feature enhancement module (DFEM), a multi-scale frequency feature decomposition module (MF$^{2}$DM), and a hierarchical frequency feature fusion module (HF$^{3}$M). Specifically, DFEM constructs an adaptive cross-modal fusion feature from average and absolute-difference cues and then extracts differential features to better exploit complementary information between optical and SAR features. MF$^{2}$DM decomposes these differential features into low-frequency contextual and high-frequency detail representations to capture structural context, boundary information, and local-detail information. HF$^{3}$M adaptively balances the contributions of optical and SAR features within each frequency branch and selectively fuses high-frequency details with low-frequency context to obtain more discriminative fused features. Extensive experiments on multiple public datasets demonstrate that F$^{2}$DFNet achieves state-of-the-art detection performance among the compared methods. The code is available at \url{https://github.com/CNINAOBN/F2DFNet}.
\end{abstract}


\IEEEpeerreviewmaketitle

\section{Introduction}\label{sec:introduction}

\IEEEPARstart{R}{emote} sensing object detection is a fundamental computer vision task that aims to identify and localize objects of interest in aerial and satellite images, which is widely used in environmental monitoring \cite{li2025stdet}, disaster assessment \cite{xie2022damage}, urban planning \cite{liu2024dntr}, and infrastructure inspection \cite{zhou2026transmission}. Compared with natural-scene images, remote sensing images are typically acquired from a top-down perspective and exhibit substantial variations in object scale, orientation, and aspect ratio, together with complex backgrounds and densely distributed instances. When objects with arbitrary orientations are represented by horizontal bounding boxes (HBBs), substantial irrelevant background is often included, and excessive overlap between the bounding boxes of neighboring instances frequently occurs in densely distributed scenes. To address these limitations, oriented bounding boxes (OBBs) have been widely adopted to provide tighter spatial representations and more precise localization in remote sensing images \cite{xia2018dota,xie2021orientedrcnn,zhang2025rsar}.

Under complex observation conditions, relying on a single modality limits the discriminative information available for object recognition and localization \cite{li2024sfsconv}. In favorable illumination conditions, optical images can provide rich color, texture, and geometric appearance cues, which facilitate object classification and boundary localization of the detection model, but they are susceptible to cloud occlusion, illumination variations, and adverse weather conditions \cite{wang2025m4sar}. SAR images, by contrast, are acquired through active microwave imaging and are comparatively robust to illumination changes and unfavorable weather conditions, while providing information about the structural and scattering characteristics of objects. Nevertheless, SAR images are often affected by speckle noise, fragmented scattering responses, and limited semantic expressiveness \cite{li2024sfsconv,wang2025m4sar,wang2023cold}. Optical and SAR images therefore exhibit substantial complementarity in terms of texture and semantic information, structural responses, and environmental adaptability. Benchmark studies based on paired optical--SAR datasets have further demonstrated the benefits of jointly exploiting the two modalities for object detection in complex remote sensing scenes \cite{wang2025m4sar,ruan2025ogsod2}.

Existing single-modality detectors have achieved considerable progress in remote sensing object detection. For example, Oriented R-CNN \cite{xie2021orientedrcnn} employs an efficient oriented region proposal network to improve the accuracy and efficiency of oriented object detection in optical remote sensing images, and SFS-Conv \cite{li2024sfsconv} enhances feature diversity through spatial--frequency selection to achieve efficient SAR object detection. In addition, Zhang et al. \cite{zhang2025rsar} introduce a unit-cycle-constrained angle resolver to improve angle prediction accuracy and establish a large-scale benchmark for rotated SAR object detection. Nevertheless, optical-only detectors remain vulnerable to cloud occlusion and illumination variations, whereas SAR-only detectors are affected by speckle noise and limited semantic information. To this end, various multimodal object detection methods have been proposed. For example, CFT \cite{fang2021cft} employs self-attention to model intra-modal and inter-modal dependencies, thereby enhancing complementary feature interaction. CSSA \cite{cao2023cssa} combines channel switching and spatial attention to improve cross-modal feature fusion with low computational overhead, and ICAFusion \cite{shen2024icafusion} adopts iterative cross-attention to enhance multimodal feature aggregation. More recently, PLVAM-DETR \cite{zhang2026plvam} incorporates patch-level visibility awareness and frequency-specific fusion to exploit complementary information under varying imaging conditions. DSAFormer \cite{wu2026dsaformer} employs spatial and channel sparse cross-attention to suppress irrelevant interactions and enhance feature representations. Moreover, E2E-OSDet \cite{wang2025m4sar} employs a cross-modal Mamba interaction module to capture long-range cross-modal dependencies and alleviate feature-domain bias, together with an area-attention fusion module to emphasize salient local regions. These methods demonstrate the effectiveness of cross-modal interaction and adaptive feature fusion in multimodal object detection.

Despite these advances, effectively exploiting complementary information from paired optical and SAR images remains many challenges. Multimodal features exhibit distinct spatial-variation characteristics, ranging from slowly varying structural context to rapidly varying local details and noise. Treating these features equally weakens structural context and obscures local details \cite{chen2024freqfusion,li2025fd2net}. Since optical and SAR features contribute differently to the low-frequency and high-frequency branches, a unified fusion strategy cannot properly balance their respective contributions. Further, the indiscriminate fusion of high-frequency details introduces noise into the fused features \cite{chen2024freqfusion,liu2026asifcd}.

To address these weaknesses, we propose a frequency feature decomposition and fusion network with differential feature enhancement (F$^{2}$DFNet) for optical--SAR oriented object detection, which consists of a differential feature enhancement module (DFEM), a multi-scale frequency feature decomposition module (MF$^{2}$DM), and a hierarchical frequency feature fusion module (HF$^{3}$M). DFEM first constructs an adaptive cross-modal fusion feature from average and absolute-difference cues. The differential features are then obtained by subtracting this fusion feature from the original optical and SAR features. MF$^{2}$DM then decomposes the differential features into low-frequency contextual and high-frequency detail features through three sequential 3×3 depthwise convolutions with different dilation rates and inter-level residual connections, while directional convolutions further refine high-frequency structures. Finally, HF$^{3}$M fuses optical and SAR features within each frequency branch using channel-wise fusion weights and then applies adaptive gating to fuse the low-frequency and high-frequency features, balancing structural context and local details.

The main contributions of this work are summarized as follows:
\begin{itemize}
    \item We propose F$^{2}$DFNet to exploit inter-modal complementary information and achieve feature enhancement for optical--SAR oriented object detection. Compared with other excellent methods, F$^{2}$DFNet achieves state-of-the-art (SOTA) detection performance on multiple benchmark datasets.

    \item A differential feature enhancement module (DFEM) is designed to boost cross-modal feature representations, which constructs an adaptive cross-modal fusion feature using average and absolute-difference cues and extracts differential features from the optical and SAR features.

    \item A multi-scale frequency feature decomposition module (MF$^2$DM) is developed to divide structural context and local details, which decomposes differential features into low-frequency contextual and high-frequency detail features through sequential depthwise convolutions and inter-level residual connections, while directional convolutions refine high-frequency structures.

    \item A hierarchical frequency feature fusion module (HF$^3$M) is proposed to achieve hierarchical fusion of cross-modal frequency features, which fuses multimodal features within each frequency branch using channel-wise fusion weights and then combines the results from different frequency branches via adaptive gating.
\end{itemize}

The remainder of this paper is organized as follows. Section~\ref{sec:related_work} reviews related work. Section~\ref{sec:method} introduces the proposed methods. Section~\ref{sec:experiments} reports the experimental results and ablation studies. Finally, Section~\ref{sec:conclusion} concludes this paper.


\section{Related Work}\label{sec:related_work}

\subsection{Optical--SAR Object Detection}
\label{subsec:optical_sar_detection}

Single-modality object detection has been widely studied \cite{cheng2016survey,lang2025sarsurvey}. For optical object detection, ReDet~\cite{han2021redet} introduces a rotation-equivariant backbone and rotation-invariant RoI Align to extract rotation-aware features, thereby improving oriented object localization while reducing model complexity. For SAR object detection, DRBox-v2~\cite{an2019drboxv2} combines multi-layer rotated prior boxes with a feature pyramid network to enhance small-target detection, and a refined rotated-box encoding scheme and focal loss with hard-negative mining are further adopted to improve localization accuracy and alleviate sample imbalance. However, single-modality detectors are inherently constrained by the information available from a single sensor, which limits their robustness under complex environmental conditions.

To this end, various optical--SAR object detection methods have been developed. CFCFNet~\cite{ding2025cfcfnet} combines cloud removal, cross-modal feature calibration, and dynamic fusion to mitigate optical degradation and improve detection under cloud occlusion. QDFNet~\cite{zhao2026qdfnet} employs dynamic modality quality assessment and reliability-guided fusion to suppress unreliable features under degraded or missing-modality conditions. CGPSI-GWF~\cite{jiang2026cgpsi} integrates correlation-guided progressive spatial interaction with gated weight fusion to enhance complementary target features and suppress background clutter. In addition, MHFNet~\cite{zhang2026mhfnet} combines feature alignment, an uncertainty-aware shape-IoU loss, and probabilistic decision fusion to mitigate spatial misalignment and improve detection performance for optical--SAR ship detection. These studies have improved detection performance under various challenging imaging conditions. Nevertheless, effectively exploiting heterogeneous features from the two modalities remains challenging, particularly when complementary structural information, local details, and noise need to be distinguished during feature fusion.

\subsection{Cross-Modal Feature Enhancement}
\label{subsec:common_private_representation}

Cross-modal feature enhancement aims to leverage complementary information from heterogeneous sensors while reducing interference during feature interaction. Attention-based approaches provide an effective means of exchanging information between modalities. For example, ICAFusion~\cite{shen2024icafusion} employs iterative cross-attention to aggregate complementary features and enhance multimodal representations. C$^{2}$Former~\cite{yuan2024c2former} combines inter-modality cross-attention with adaptive feature sampling to obtain calibrated and complementary features while reducing computational complexity. LCAFNet~\cite{wu2026lcafnet} adopts visible-guided and infrared-guided cross-attention to enhance complementary feature interactions, followed by gated fusion for adaptive feature integration. Furthermore, CDFNet~\cite{wu2026cdfnet} performs cross-modal feature enhancement through spatial and channel interactions and employs cross-dimensional fusion to improve feature discrimination.

In addition to cross-modal interaction, several studies have explored the differentiated enhancement of complementary and modality-dependent features. CMAFF~\cite{fang2022cmaff} employs common-modality selection and differential-modality enhancement to preserve informative features and reduce redundancy. DFANet~\cite{zhang2024dfanet} employs divergence-guided antagonistic feature extraction and attention-based differential feature fusion to preserve informative modality-specific features. CFFDNet~\cite{hu2025cffdnet} incorporates differential-feature spatial complementarity and gated weighted fusion to enhance modality-dependent features and improve complementary information utilization. Overall, existing approaches have explored cross-modal complementarity through attention-based interaction and common- and differential-feature modeling. In contrast, we obtain a robust fused feature via an enhanced adaptive fusion approach and acquire modality-wise differential features by subtracting it from the original optical and SAR features.

\subsection{Frequency-Aware Feature Fusion}
\label{subsec:frequency_aware_fusion}

Frequency-aware modeling has been extensively investigated in image restoration~\cite{luan2025fmambair}, semantic segmentation~\cite{li2026frednet}, and object detection~\cite{zhi2025saffdetr}. Relatively low-frequency components are often associated with regional consistency and broader structural context, whereas high-frequency components can contain object boundaries, local textures, and noise. These characteristics have motivated the development of frequency-aware convolution and feature fusion methods. For example, OctConv~\cite{chen2019octconv} separates feature maps into high-frequency and low-frequency groups and processes the low-frequency group at reduced spatial resolution to decrease spatial redundancy and computational cost. FreqFusion~\cite{chen2024freqfusion} combines adaptive low-pass filtering, high-pass filtering, and feature resampling to improve regional consistency and preserve boundary details in hierarchical feature fusion.

Frequency-aware modeling has also been explored in multimodal object detection. In visible--infrared detection, MMI-Det~\cite{zeng2024mmidet} employs a fusion focus module to extract complementary frequency-spectrum features and emphasize salient target regions. WtCAFNet~\cite{hu2026wtcafnet} combines wavelet convolution with cross-attention and modality-adaptive weighting to enhance low-frequency features and improve cross-modal fusion. FreDFT~\cite{wu2025fredft} employs multimodal frequency-domain attention based on the fast Fourier transform (FFT) and mixed-scale frequency-domain feed-forward processing to capture cross-modal correlations and enhance multimodal representations. FD2-Net~\cite{li2025fd2net} employs a high-frequency unit based on the discrete cosine transform (DCT) and a low-frequency unit with a dynamic receptive field to exploit complementary frequency information. WaveMamba~\cite{zhu2025wavemamba} applies the discrete wavelet transform (DWT) to decompose multimodal features into frequency subbands, followed by Mamba-based fusion of low-frequency subbands and enhancement of high-frequency details. For optical--SAR detection, ASIF-CD~\cite{liu2026asifcd} explores adaptive spatial--frequency interaction to reduce modality discrepancies and background interference, thereby improving cross-modal feature utilization. A foundation-model-guided approach~\cite{jiang2026foundation} uses Mamba to model low-frequency context and convolutions to enhance high-frequency details, with adaptive gating to incorporate foundation-model priors into optical--SAR feature fusion. Overall, existing methods exploit frequency information through transform-based decomposition, frequency-domain attention, and spatial-domain filtering. In contrast, we construct low- and high-spatial-variation representations directly in the spatial domain through multi-scale depthwise filtering and inter-level differences, without explicitly transforming features into frequency-domain representations. 

\begin{figure*}[!t]
    \centering
    \includegraphics[width=\textwidth]{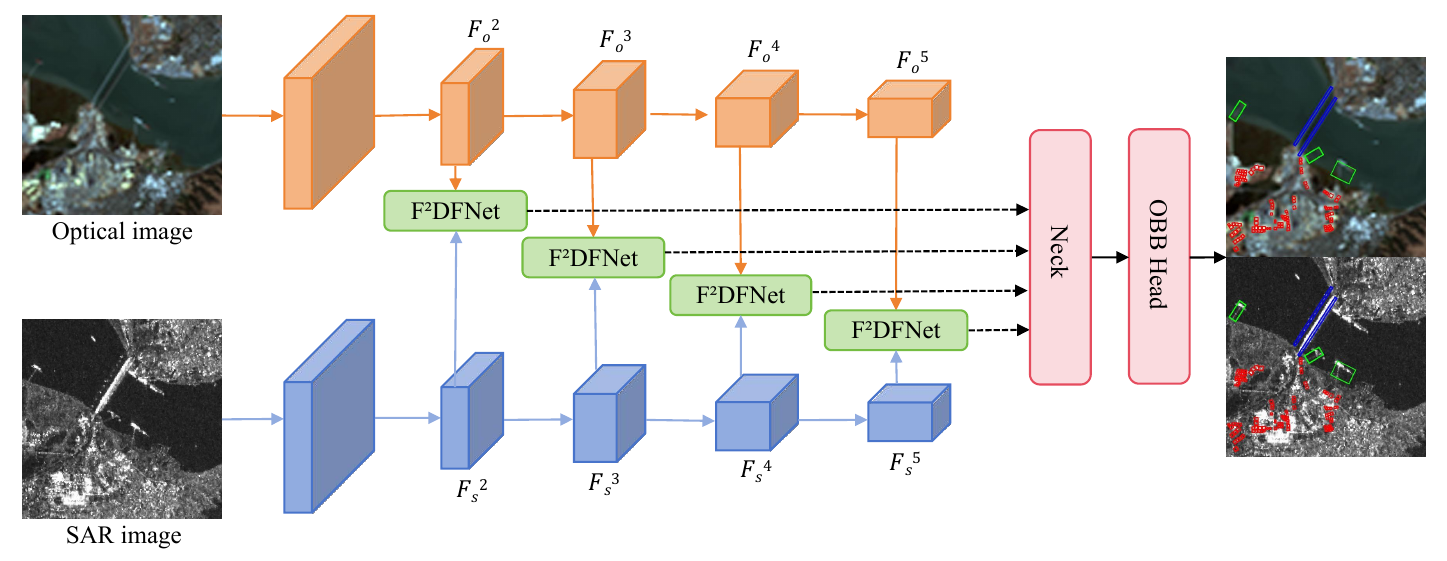}
    \caption{Overall architecture of the proposed optical--SAR oriented object detection framework.}
    \label{fig:framework}
\end{figure*}

\section{Methodology}\label{sec:method}

\subsection{Overall Architecture}\label{subsec:overall_architecture}

The overall architecture of the proposed optical--SAR oriented object detection framework is illustrated in Fig.~\ref{fig:framework}. It consists of two parallel YOLO11-based backbone networks \cite{jocher2024yolo11}, four F$^{2}$DFNets for multi-scale cross-modal feature fusion, a feature aggregation neck, and an oriented object detection head. Two backbone networks with identical architectures are employed to extract multi-scale features from the optical and SAR modalities, respectively, which can be formulated as:
\begin{equation}\label{eq:backbone}
    \begin{aligned}
    \{F_o^k\}_{k\in\mathcal{K}} &= \mathcal{B}_o(I_o), \\
    \{F_s^k\}_{k\in\mathcal{K}} &= \mathcal{B}_s(I_s).
    \end{aligned}
\end{equation}
\noindent where $I_o$ and $I_s$ are the optical and SAR input images, respectively. $\mathcal{B}_o$ and $\mathcal{B}_s$ stand for the two independent backbone networks. $\mathcal{K}=\{2,3,4,5\}$ indicates the S2--S5 feature stages. $F_o^k$ and $F_s^k$ denote the optical and SAR features at stage $k$, respectively.

\begin{figure}[!tbp]
    \centering
    \includegraphics[width=\columnwidth]{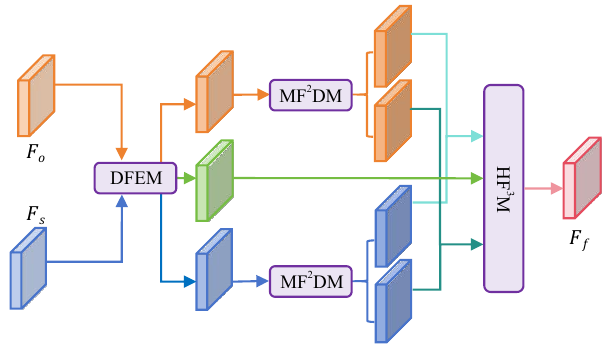}
    \caption{Overview of F$^{2}$DFNet, which consists of the differential feature enhancement module (DFEM), the multi-scale frequency feature decomposition module (MF$^{2}$DM), and the hierarchical frequency feature fusion module (HF$^{3}$M).}
    \label{fig:rfhdet_module}
\end{figure}

To fuse optical and SAR features, we propose F$^{2}$DFNet, as illustrated in Fig.~\ref{fig:rfhdet_module}. It consists of DFEM, MF$^{2}$DM, and HF$^{3}$M, which are designed for differential feature extraction, frequency-aware feature decomposition, and hierarchical feature fusion, respectively. F$^{2}$DFNet is deployed at each of the four feature scales to fuse corresponding optical and SAR features, which can be expressed as:
\begin{equation}
F_f^k=\mathrm{F}^{2}\mathrm{DFNet}^{k}
(F_s^k,F_o^k),\quad k\in\mathcal K.
\end{equation}
\noindent where $\mathrm{F}^{2}\mathrm{DFNet}^{k}$ is the F$^{2}$DFNet module at feature stage $k$, and $F_f^k$ denotes the corresponding fused feature.

Subsequently, the multi-scale fused features are fed into a neck for feature aggregation \cite{lin2017fpn,liu2018panet}, followed by an oriented bounding box (OBB) detection head for object classification and localization. The resulting predictions can be represented as:
\begin{equation}\label{eq:detection}
    P_{cls},P_{obb} = \mathcal{D}\!\left(\mathcal{N}\!\left(F_f^2,F_f^3,F_f^4,F_f^5\right)\right),
\end{equation}
\noindent where $\mathcal{N}$ and $\mathcal{D}$ stand for the feature aggregation neck and OBB detection head, respectively. $P_{cls}$ and $P_{obb}$ denote the predicted object category and bounding box.

\subsection{Differential Feature Enhancement Module}\label{subsec:rcpd}
\begin{figure}[!tbp]
    \centering
    \includegraphics[width=0.66\columnwidth]{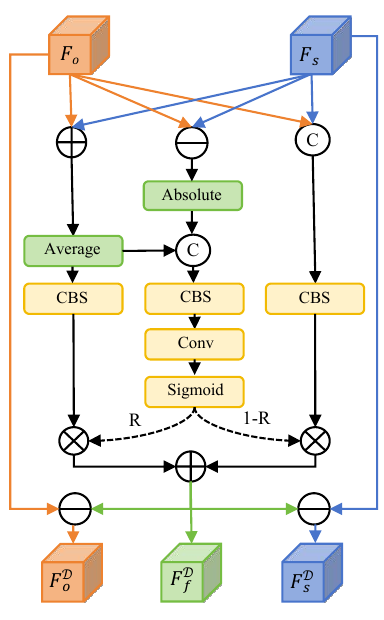}
    \caption{Structure of the differential feature enhancement module (DFEM). CBS denotes a $1\times1$ convolution followed by batch normalization and SiLU activation.}
    \label{fig:rcpd}
\end{figure}
To enhance cross-modal feature representations, we propose the differential feature enhancement module (DFEM), as illustrated in Fig.~\ref{fig:rcpd}. DFEM constructs an adaptive cross-modal fusion feature using the average and absolute-difference features and obtains differential features by subtracting this fusion feature from the original optical and SAR features.

For optical feature $F_o$ and SAR feature $F_s$ at the same scale, their average feature $F^{a}$ and absolute-difference feature $F^{d}$ are first calculated as:
\begin{equation}
    \begin{aligned}
        F^{a}&=\frac{F_s+F_o}{2},\\
        F^{d}&=\left|F_s-F_o\right|.
    \end{aligned}
    \label{eq:rcpd_avg_difference}
\end{equation}
\noindent where \(F^a\) and \(F^d\) stand for the cross-modal average feature and absolute-difference feature, respectively. As defined in Fig. 3, CBS denotes a \(1\times1\) convolution followed by batch normalization (BN) and SiLU activation. In the adaptive-weight generation branch, the average and absolute-difference features are first concatenated along the channel dimension and processed by CBS to obtain the intermediate feature \(F_r\). Subsequently, \(F_r\) is passed through another \(1\times1\) convolution followed by a Sigmoid function to generate the adaptive fusion weight \(R\). In parallel, the average feature \(F^a\) and the concatenated optical and SAR features \([F_s,F_o]\) are separately processed by CBS to obtain \(F^{\mathcal{D},a}\) and \(F^{\mathcal{D},\mathrm{cat}}\), respectively. The above operations can be formulated as:
\begin{equation}
\begin{aligned}
    F_r &=\operatorname{CBS}([F^{a},F^{d}]),\\
    R &=\operatorname{Sigmoid}(\operatorname{Conv}_{1\times1}(F_r)),\\
    F^{\mathcal{D},a} &=\operatorname{CBS}(F^{a}),\\
    F^{\mathcal{D},\mathrm{cat}} &=\operatorname{CBS}([F_s,F_o]).
\end{aligned}
\label{eq:rcpd_branch_features}
\end{equation}
\noindent where $[\cdot,\cdot]$ denotes channel-wise concatenation, and $\operatorname{CBS}$ stands for a $1\times1$ convolution followed by BN and SiLU. $F_r$ is the intermediate feature used to generate the adaptive fusion weight $R$. $F^{\mathcal{D},a}$ and $F^{\mathcal{D},\mathrm{cat}}$ represent the outputs of the Average and Concatenation operations, respectively.

Next, the two branch outputs are adaptively combined according to the learned fusion weight. The differential features are obtained by subtracting the resulting fusion feature from the original modality features:
\begin{equation}
\begin{aligned}
    F_f^{\mathcal{D}}
    &=R\odot F^{\mathcal{D},a}+(1-R)\odot F^{\mathcal{D},\mathrm{cat}},\\
    F_o^{\mathcal{D}}&=F_o-F_f^{\mathcal{D}},\\
    F_s^{\mathcal{D}}&=F_s-F_f^{\mathcal{D}}.
\end{aligned}
\label{eq:rcpd_decomposition}
\end{equation}
\noindent where $\odot$ represents element-wise multiplication. $F_f^{\mathcal{D}}$ is the adaptive cross-modal fusion feature. $F_o^{\mathcal{D}}$ and $F_s^{\mathcal{D}}$ denote the optical and SAR differential features, respectively.

\subsection{Multi-Scale Frequency Feature Decomposition Module}
\label{subsec:dmsfd}

\begin{figure}[!tbp]
    \centering
    \includegraphics[width=0.94\columnwidth]{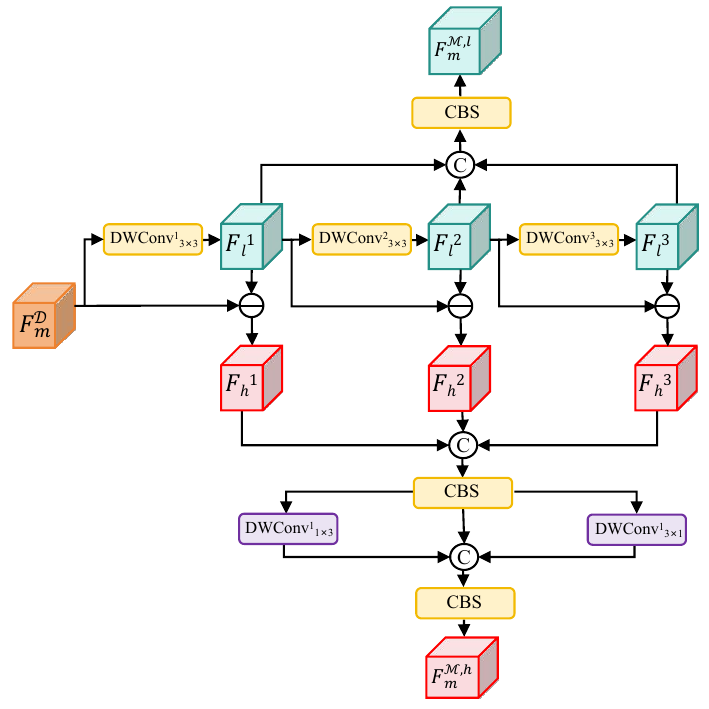}
    \caption{Structure of the proposed multi-scale frequency feature decomposition module (MF$^{2}$DM) for modality $m\in\{o,s\}$.}
    \label{fig:dmsfd}
\end{figure}

To distinguish contextual information from rapidly varying local details in the differential features, we design a multi-scale frequency feature decomposition module (MF$^{2}$DM). As illustrated in Fig.~\ref{fig:dmsfd}, MF$^{2}$DM decomposes differential features into low-frequency contextual and high-frequency detail representations through three sequential 3×3 depthwise convolutions and inter-level residuals in the spatial domain.

\begin{figure*}[!t]
\centering
\includegraphics[width=\textwidth]{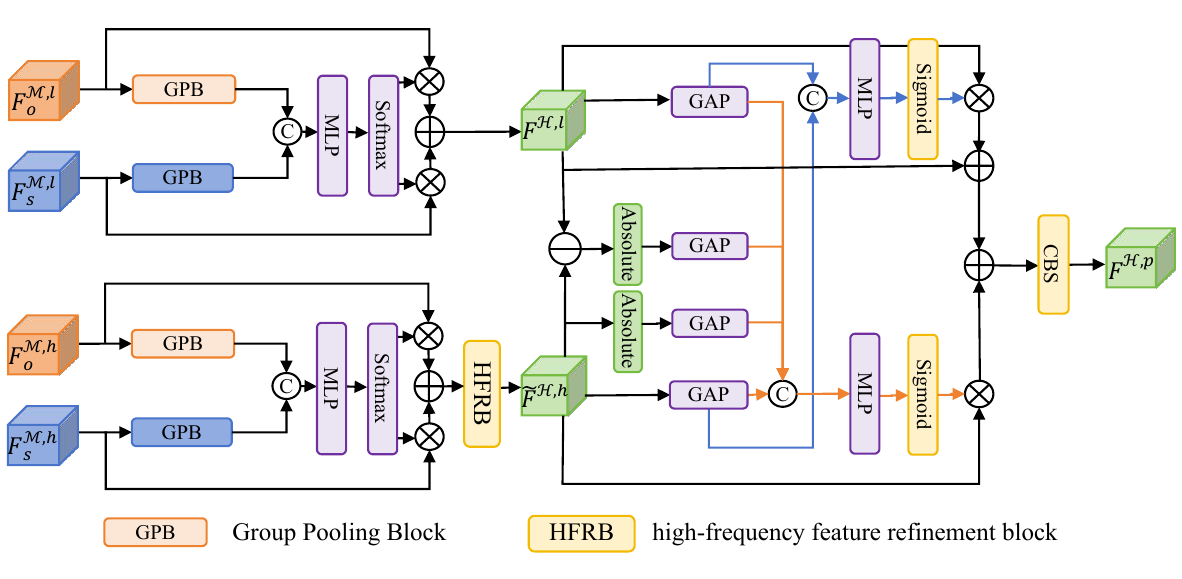}
\caption{Structure of the hierarchical frequency feature fusion module (HF$^3$M).}
\label{fig:hf3m}
\end{figure*}

Here, low-frequency and high-frequency refer to relatively slow and rapid spatial variations, respectively, rather than explicit spectra obtained through a frequency-domain transform. For each modality $m\in\{o,s\}$, the differential feature $F_m^{\mathcal{D}}$ is processed by three sequential $3\times3$ depthwise convolutions (DWConv). Unlike conventional depthwise convolution with unconstrained kernel weights, the learnable kernel parameters of each channel are normalized over the spatial positions of the kernel using Softmax:
\begin{equation}
K_{i,c}(u)=
\frac{\exp(\Theta_{i,c}(u))}
{\sum_{v\in\Omega}\exp(\Theta_{i,c}(v))},
\quad u\in\Omega.
\label{eq:normalized_dw_kernel}
\end{equation}
where $i\in\{1,2,3\}$ denotes the convolutional stage, $c$ is the channel index, and $\Omega$ is the set of positions in the $3\times3$ kernel. The normalized kernel weights are positive and sum to one within each channel.

The three depthwise convolutions are applied sequentially as follows:
\begin{equation}
\begin{aligned}
F_l^1&=\operatorname{DWConv}_{3\times3}^{1}(F_m^{\mathcal{D}}),\\
F_l^2&=\operatorname{DWConv}_{3\times3}^{2}(F_l^1),\\
F_l^3&=\operatorname{DWConv}_{3\times3}^{3}(F_l^2).
\end{aligned}
\label{eq:sequential_dwconv}
\end{equation}
where $\operatorname{DWConv}_{3\times3}^{i}$ denotes a $3\times3$ depthwise convolution with dilation rate $i$. These depthwise convolutions use the normalized channel-wise kernel weights $K_{i,c}$ defined in (7) to progressively aggregate contextual information at different spatial scales.

The low-frequency representation is constructed by aggregating the three convolutional outputs, whereas the high-frequency representation is formed from the residuals between the input and successive convolutional stages. The inter-level residuals are defined as follows:
\begin{equation}\label{eq:interlevel_residuals}
\begin{aligned}
F_h^1&=F_m^{\mathcal{D}}-F_l^1,\\
F_h^2&=F_l^1-F_l^2,\\
F_h^3&=F_l^2-F_l^3.
\end{aligned}
\end{equation}
Considering that the boundaries and local structures of oriented remote sensing objects extend along different directions, MF$^{2}$DM further employs horizontal and vertical depthwise convolutions to refine the directional information in the initial high-frequency representation \cite{ding2019acnet}:
\begin{equation}
\begin{aligned}
F_m^{\mathcal{M},l}
&=\operatorname{CBS}([F_l^1,F_l^2,F_l^3]),\\
F_h^c
&=\operatorname{CBS}([F_h^1,F_h^2,F_h^3]),\\
F_m^{\mathcal{M},h}
&=\operatorname{CBS}\bigl([F_h^c,
\operatorname{DWConv}_{1\times3}^{1}(F_h^c),\\
&\qquad\operatorname{DWConv}_{3\times1}^{1}(F_h^c)]\bigr).
\end{aligned}
\label{eq:dmsfd_low_high}
\end{equation}
where \(F_h^c\) denotes the initial high-frequency feature obtained from the concatenated inter-level residuals. \(\operatorname{DWConv}_{1\times3}^{1}\) and \(\operatorname{DWConv}_{3\times1}^{1}\) are horizontal and vertical depthwise convolutions with a dilation rate of 1, respectively.

\subsection{Hierarchical Frequency Feature Fusion Module}

Following the differential feature enhancement in DFEM and the low-frequency and high-frequency feature decomposition in MF$^2$DM, HF$^3$M is designed to balance optical and SAR contributions within each frequency branch and exploit the complementarity between low- and high-frequency features. As illustrated in Fig.~\ref{fig:hf3m}, HF$^3$M first performs cross-modal channel fusion separately in the low-frequency and high-frequency branches. The fused high-frequency feature is then refined and selectively fused with the low-frequency feature to produce a more discriminative representation that preserves structural context, incorporates useful local details, and limits potentially noisy high-frequency contributions.

For each frequency branch $\nu\in\{l,h\}$, the optical and SAR feature maps $F_o^{\mathcal M,\nu}$ and $F_s^{\mathcal M,\nu}$ are separately processed by Group Pooling Blocks (GPBs). Each GPB applies global average pooling (GAP), global maximum pooling (GMP)~\cite{woo2018cbam}, and an absolute-value operation on the input feature map followed by GAP. The outputs of these three pooling operations are concatenated along the channel dimension to form a pooled feature representation, denoted by $\bar F_m^{\mathcal M,\nu}$. The resulting optical and SAR feature representations are then concatenated and fed into an MLP. The MLP output is normalized by Softmax along the modality dimension to generate channel-wise fusion weights. This procedure is independently applied to the low-frequency and high-frequency branches. The overall process can be expressed as:
\begin{equation}\label{eq:hf3m_weights}
\begin{aligned}
\bar F_m^{\mathcal M,\nu}
=&\big[
\operatorname{GAP}(F_m^{\mathcal M,\nu}),
\operatorname{GMP}(F_m^{\mathcal M,\nu}),
\operatorname{GAP}(|F_m^{\mathcal M,\nu}|)
\big],\\
W_o^\nu
=&\left[\operatorname{Softmax}\left(
\operatorname{MLP}\left(
[\bar F_o^{\mathcal M,\nu},\bar F_s^{\mathcal M,\nu}]
\right)\right)\right]_o,\\
W_s^\nu
=&\left[\operatorname{Softmax}\left(
\operatorname{MLP}\left(
[\bar F_o^{\mathcal M,\nu},\bar F_s^{\mathcal M,\nu}]
\right)\right)\right]_s.
\end{aligned}
\end{equation}
where $m\in\{o,s\}$ denotes the optical and SAR modalities, respectively. $\bar F_m^{\mathcal M,\nu}$ is the pooled feature representation generated by the corresponding GPB. The MLP output is arranged into two modality-specific channel groups, and Softmax is applied along the modality dimension.

The optical and SAR features are fused through weighted summation within each frequency branch:
\begin{equation}\label{eq:hf3m_crossmodal_fusion}
F^{\mathcal H,\nu}=
W_o^\nu\odot F_o^{\mathcal M,\nu}
+W_s^\nu\odot F_s^{\mathcal M,\nu}
,\quad \nu\in\{l,h\}.
\end{equation}
where $\odot$ denotes element-wise multiplication. The superscript $\mathcal{H}$ is used to represent the tag of the HF$^{3}$M output. CBS represents a $1\times1$ convolution followed by batch normalization (BN) and SiLU activation, as defined in Section~III-B.

Subsequently, the fused high-frequency feature $F^{\mathcal H,h}$ is further refined by a high-frequency feature refinement block (HFRB), which consists of two CBS blocks and a $3\times3$ depthwise convolutional layer (DWConv). The DWConv is located between two CBS blocks. The refined high-frequency feature $\widetilde F^{\mathcal H,h}$ and the low-frequency feature $F^{\mathcal H,l}$ are then jointly processed to obtain two pooled feature representations for high-frequency selection and low-frequency modulation, respectively~\cite{chen2024freqfusion}:
\begin{equation}\label{eq:hf3m_descriptors}
\begin{aligned}
\widetilde F^{\mathcal H,h}
&=\operatorname{CBS}\left(\operatorname{DWConv}_{3\times3}
\left(\operatorname{CBS}(F^{\mathcal H,h})\right)\right),\\
\bar F^{\mathcal H,h}
&=\big[\operatorname{GAP}(F^{\mathcal H,l}),
\operatorname{GAP}(\widetilde F^{\mathcal H,h}),\\
&\qquad\operatorname{GAP}(|\widetilde F^{\mathcal H,h}|),
\operatorname{GAP}(|F^{\mathcal H,l}-\widetilde F^{\mathcal H,h}|)\big],\\
\bar F^{\mathcal H,l}
&=\big[\operatorname{GAP}(F^{\mathcal H,l}),
\operatorname{GAP}(\widetilde F^{\mathcal H,h})\big].
\end{aligned}
\end{equation}

Each pooled feature representation is passed through an MLP followed by a Sigmoid activation to obtain its channel-wise weight $W_h$ or $W_l$. These weights are used for high-frequency selection and low-frequency modulation, respectively:
\begin{equation}\label{eq:hf3m_gated_fusion}
\begin{aligned}
W_h&=\operatorname{Sigmoid}\left(\operatorname{MLP}(\bar F^{\mathcal H,h})\right),\\
W_l&=\operatorname{Sigmoid}\left(\operatorname{MLP}(\bar F^{\mathcal H,l})\right),\\
F^{\mathcal H,p}&=\operatorname{CBS}\left(
F^{\mathcal H,l}\odot(1+W_l)
+\widetilde F^{\mathcal H,h}\odot W_h
\right).
\end{aligned}
\end{equation}
where $W_h$ and $W_l$ denote the high-frequency and low-frequency channel-wise weights, respectively. $F^{\mathcal H,p}$ denotes the output of HF$^3$M after the CBS projection.

Finally, the output of HF$^3$M is added to the adaptive cross-modal fusion feature $F_f^{\mathcal D}$ from DFEM to obtain the final fused feature:
\begin{equation}\label{eq:hf3m_output}
F_f=F_f^{\mathcal D}+F^{\mathcal H,p}.
\end{equation}

\subsection{Loss function}
\label{subsec:detection_objective}

Following the E2E-OSDet \cite{wang2025m4sar}, the overall loss function of the proposed optical--SAR oriented object detector can be expressed as:
\begin{equation}
    \mathcal{L}
    =
    \mathcal{L}_{\mathrm{box}}
    +
    \mathcal{L}_{\mathrm{cls}}
    +
    \mathcal{L}_{\mathrm{dfl}},
    \label{eq:total_loss}
\end{equation}
where $\mathcal{L}_{\mathrm{box}}$ denotes the oriented bounding-box regression loss based on probabilistic intersection-over-union (ProbIoU) \cite{murrugarra2024probiou}. $\mathcal{L}_{\mathrm{cls}}$ denotes the binary cross-entropy (BCE) loss used for category prediction \cite{jocher2023yolov8}. $\mathcal{L}_{\mathrm{dfl}}$ denotes the distribution focal loss used to optimize the discrete distributions of bounding-box distances \cite{li2020gfl}.

\section{Experiments}\label{sec:experiments}

\subsection{Datasets}\label{subsec:datasets}
\noindent\textbf{1) M4-SAR:}
The M4-SAR dataset \cite{wang2025m4sar} is a large-scale benchmark developed for optical--SAR joint object detection and is characterized by multiple resolutions, polarizations, scenes, and data sources. It contains 112,174 spatially registered optical--SAR image pairs with an image size of $512\times512$ pixels. A total of 981,862 arbitrarily oriented object instances are annotated across six categories: bridge, harbor, oil tank, playground, airport, and wind turbine.

\noindent\textbf{2) OGSOD-1.0:}
The OGSOD-1.0 dataset \cite{wang2023cold} is a public optical--SAR remote sensing object detection benchmark, which is composed of accurately co-registered optical and SAR image pairs. The dataset contains 14,664 image pairs for training and 3,667 image pairs for testing, all of which are cropped into $256\times256$ image patches. It provides annotations for more than 48,000 object instances belonging to three categories: bridge, harbor, and oil tank.

\noindent\textbf{3) OGSOD-2.0:}
The OGSOD-2.0 dataset \cite{ruan2025ogsod2} is an extended optical--SAR oriented object detection benchmark, which is constructed on the basis of the OGSOD-1.0 dataset. To address its limited number of object instances and the lack of high-quality oriented annotations in the OGSOD-1.0 dataset, the OGSOD-2.0 dataset introduces additional optical--SAR image pairs and oriented object annotations. It contains 20,359 optical--SAR image pairs, including 14,250 for training, 2,035 for validation, and 4,074 for testing, with more than 54,000 high-quality oriented annotations covering bridge, harbor, and oil tank.

\begin{table*}[!t]
    \centering

    \caption{Quantitative results on the M4-SAR dataset. Best values are bold, and second-best values are underlined.}
    \label{tab:m4sar_results}

    \footnotesize
    \setlength{\tabcolsep}{3.0pt}
    \renewcommand{\arraystretch}{1.00}

    \begin{tabular*}{\textwidth}{@{\extracolsep{\fill}}lcc*{9}{c}@{}}
        \toprule
        \multicolumn{1}{c}{\multirow{2}{*}{Methods}}
        & \multirow{2}{*}{Optical}
        & \multirow{2}{*}{SAR}
        & \multicolumn{6}{c}{Class-wise $\mathrm{AP}_{50}$ (\%) $\uparrow$}
        & \multicolumn{3}{c}{Overall (\%)} \\
        \cmidrule(lr){4-9}
        \cmidrule(lr){10-12}
        & & & Bridge & Harbor & Oil~Tank & Playground & Airport & Wind~Turbine
        & $\mathrm{mAP}_{50}\uparrow$
        & $\mathrm{mAP}_{75}\uparrow$
        & $\mathrm{mAP}\uparrow$ \\
        \midrule

        YOLOv5 \cite{jocher2020yolov5}
        & \checkmark & $\times$
        & 61.4 & 88.0 & 56.6 & 76.4 & 91.3 & 91.8
        & 77.6 & 59.8 & 52.9 \\

        YOLOv8 \cite{jocher2023yolov8}
        & \checkmark & $\times$
        & 63.6 & 88.6 & 57.9 & 80.0 & 91.3 & 92.5
        & 79.0 & 61.6 & 54.4 \\

        YOLOv10 \cite{wang2024yolov10}
        & \checkmark & $\times$
        & 65.2 & 89.9 & 58.8 & 82.3 & 90.8 & 93.5
        & 80.1 & 62.8 & 55.7 \\

        YOLO11 \cite{jocher2024yolo11}
        & \checkmark & $\times$
        & 64.3 & 90.0 & 57.8 & 80.7 & 90.9 & 91.5
        & 79.2 & 60.5 & 54.3 \\

        YOLOv12 \cite{tian2025yolov12}
        & \checkmark & $\times$
        & 62.7 & 88.6 & 57.1 & 80.1 & 91.0 & 92.7
        & 78.7 & 61.1 & 54.0 \\

        YOLO26 \cite{jocher2026yolo26}
        & \checkmark & $\times$
        & 63.0 & 88.2 & 58.3 & 80.6 & 90.3 & 90.1
        & 78.4 & 62.8 & 55.4 \\

        YOLO-Master \cite{lin2025yolomaster}
        & \checkmark & $\times$
        & 64.4 & 90.0 & 59.0 & 80.7 & \textbf{92.3} & 93.6
        & 80.0 & 63.9 & 56.3 \\

        \midrule

        YOLOv5 \cite{jocher2020yolov5}
        & $\times$ & \checkmark
        & 40.5 & 85.3 & 41.0 & 64.3 & 85.5 & 89.9
        & 67.7 & 44.0 & 41.3 \\

        YOLOv8 \cite{jocher2023yolov8}
        & $\times$ & \checkmark
        & 44.9 & 85.8 & 42.5 & 67.9 & 87.5 & 89.2
        & 69.6 & 46.1 & 43.2 \\

        YOLOv10 \cite{wang2024yolov10}
        & $\times$ & \checkmark
        & 49.8 & 87.0 & 45.5 & 73.4 & 87.9 & 90.4
        & 72.3 & 50.8 & 46.2 \\

        YOLO11 \cite{jocher2024yolo11}
        & $\times$ & \checkmark
        & 46.9 & 87.2 & 44.6 & 71.1 & 88.8 & 89.2
        & 71.3 & 48.6 & 44.7 \\

        YOLOv12 \cite{tian2025yolov12}
        & $\times$ & \checkmark
        & 46.4 & 87.7 & 43.6 & 70.8 & 90.0 & 90.7
        & 71.5 & 49.2 & 45.4 \\

        YOLO26 \cite{jocher2026yolo26}
        & $\times$ & \checkmark
        & 48.8 & 88.3 & 48.9 & 75.8 & 88.9 & 88.9
        & 73.3 & 53.8 & 48.2 \\

        YOLO-Master \cite{lin2025yolomaster}
        & $\times$ & \checkmark
        & 49.4 & 89.3 & 48.3 & 75.1 & 90.6 & 90.8
        & 73.9 & 53.1 & 48.5 \\

        \midrule

        COMO \cite{liu2026como}
        & \checkmark & \checkmark
        & 72.3 & 90.8 & 60.4 & 88.7 & 90.5 & 96.3
        & 83.2 & 66.3 & 57.9 \\

        MHFNet \cite{zhang2026mhfnet}
        & \checkmark & \checkmark
        & 73.7 & 91.4 & 61.8 & 89.9 & 90.4 & 95.6
        & 83.8 & 65.6 & 58.0 \\

        CFT \cite{fang2021cft}
        & \checkmark & \checkmark
        & 75.8 & \underline{92.5} & 61.3 & 91.6 & 90.3 & 96.3
        & 84.6 & 68.9 & 59.9 \\

        CALNet \cite{he2023calnet}
        & \checkmark & \checkmark
        & 74.8 & 92.2 & 60.7 & 91.3 & 91.6 & 97.2
        & 84.6 & 68.5 & 59.6 \\

        CSSA \cite{cao2023cssa}
        & \checkmark & \checkmark
        & 73.3 & 91.7 & 59.3 & 88.9 & 91.6 & 95.8
        & 83.4 & 66.4 & 58.0 \\

        CMADet \cite{song2024cmadet}
        & \checkmark & \checkmark
        & 70.9 & 90.7 & 52.0 & 86.4 & 91.7 & 97.1
        & 81.5 & 63.5 & 55.7 \\

        ICAFusion \cite{shen2024icafusion}
        & \checkmark & \checkmark
        & 74.7 & 91.9 & 60.9 & 91.0 & 91.8 & 96.7
        & 84.5 & 67.3 & 58.8 \\

        MMI-Det \cite{zeng2024mmidet}
        & \checkmark & \checkmark
        & 74.9 & \textbf{92.6} & 61.1 & 91.7 & 91.4 & 97.0
        & 84.8 & 68.6 & 59.8 \\

        E2E-OSDet \cite{wang2025m4sar}
        & \checkmark & \checkmark
        & \underline{77.7} & 90.7 & \underline{64.3} & \underline{91.8} & \underline{92.1} & \underline{97.8}
        & \underline{85.7} & \underline{70.3} & \underline{61.4} \\

        Ours
        & \checkmark & \checkmark
        & \textbf{86.9} & 92.4 & \textbf{85.3}
        & \textbf{94.2} & 91.5 & \textbf{98.9}
        & \textbf{91.5} & \textbf{77.1} & \textbf{65.9} \\

        \bottomrule
    \end{tabular*}
\end{table*}

\subsection{Experimental Settings}\label{subsec:experimental_settings}
All experiments are conducted on a single NVIDIA GeForce RTX 4090 GPU using Python 3.10.19 and PyTorch 2.5.1 with CUDA 12.1. The input image size is set to $512\times512$ pixels for the M4-SAR dataset and $256\times256$ pixels for both the OGSOD-1.0 and OGSOD-2.0 datasets. Data augmentation strategies, including Mosaic augmentation, random translation, random scaling, and random horizontal flipping, are applied to all three datasets. F$^{2}$DFNet is trained for 300 epochs on each dataset. The batch sizes are set to 16, 64, and 64 for the M4-SAR, OGSOD-1.0, and OGSOD-2.0 datasets, respectively. The network is optimized using stochastic gradient descent (SGD) with a momentum of 0.937 and a weight decay of $5.0\times10^{-4}$.

\subsection{Comparison with State-of-the-Art Methods}
\label{subsec:sota_comparison}

We compare F$^{2}$DFNet with representative single-modality detectors and multimodal fusion methods on the M4-SAR, OGSOD-1.0, and OGSOD-2.0 datasets. The evaluated unimodal detection methods include YOLOv5 \cite{jocher2020yolov5}, YOLOv8 \cite{jocher2023yolov8}, YOLOv10 \cite{wang2024yolov10}, YOLO11 \cite{jocher2024yolo11}, YOLOv12 \cite{tian2025yolov12}, YOLO26 \cite{jocher2026yolo26}, and YOLO-Master \cite{lin2025yolomaster}. The compared multimodal detection methods include COMO \cite{liu2026como}, MHFNet \cite{zhang2026mhfnet}, CFT \cite{fang2021cft}, CALNet \cite{he2023calnet}, CSSA \cite{cao2023cssa}, CMADet \cite{song2024cmadet}, ICAFusion \cite{shen2024icafusion}, MMI-Det \cite{zeng2024mmidet}, and E2E-OSDet \cite{wang2025m4sar}.

\begin{figure*}[t]
    \centering
    \includegraphics[width=0.94\textwidth]{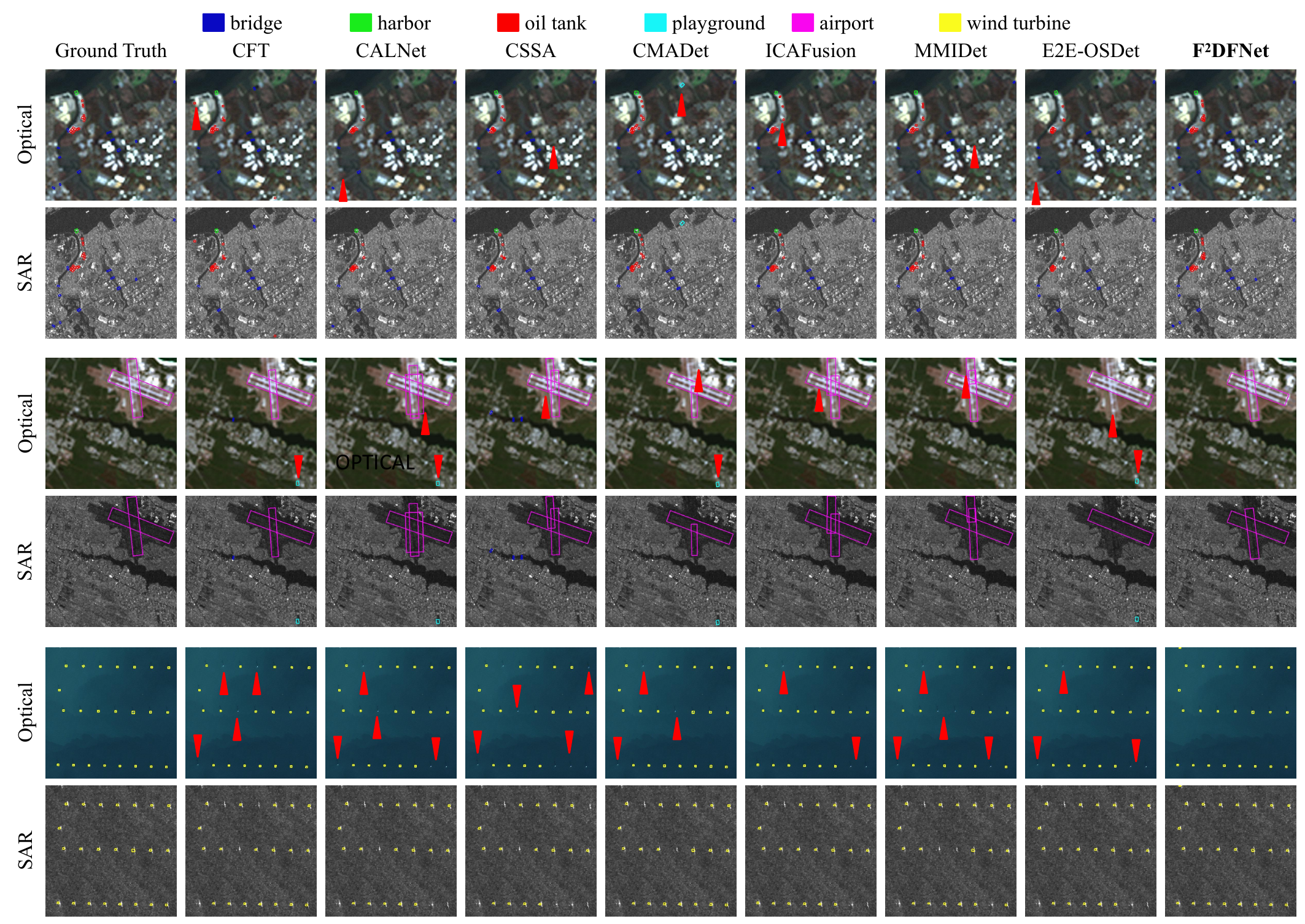}
    \caption{Qualitative comparison of different methods on three optical--SAR image pairs from the M4-SAR dataset.}
    \label{fig:m4sar_visualization}
\end{figure*}

\subsubsection{Results on the M4-SAR Dataset}

Table~\ref{tab:m4sar_results} reports the quantitative results of different methods on the M4-SAR dataset. Among the optical-only detectors, the best method, YOLO-Master, achieves an mAP$_{50}$ of 80.0\%, an mAP$_{75}$ of 63.9\%, and an mAP of 56.3\%. When only SAR images are used, the corresponding results of YOLO-Master are 73.9\%, 53.1\%, and 48.5\% on the three metrics. Overall, most multimodal methods obtain better performance than the unimodal baselines, demonstrating the effectiveness of optical--SAR feature fusion.

F$^{2}$DFNet achieves the best overall detection performance among the compared methods, attaining an mAP$_{50}$ of 91.5\%, an mAP$_{75}$ of 77.1\%, and an mAP of 65.9\%. Compared with the strongest previous multimodal detector, E2E-OSDet, F$^{2}$DFNet improves the three metrics by 5.8, 6.8, and 4.5 percentage points, respectively. These results suggest that F$^{2}$DFNet effectively exploits both the semantic and textural information of optical images and the structural and scattering cues of SAR images.

\begin{figure*}[!t]
    \centering
    \includegraphics[width=0.94\textwidth]{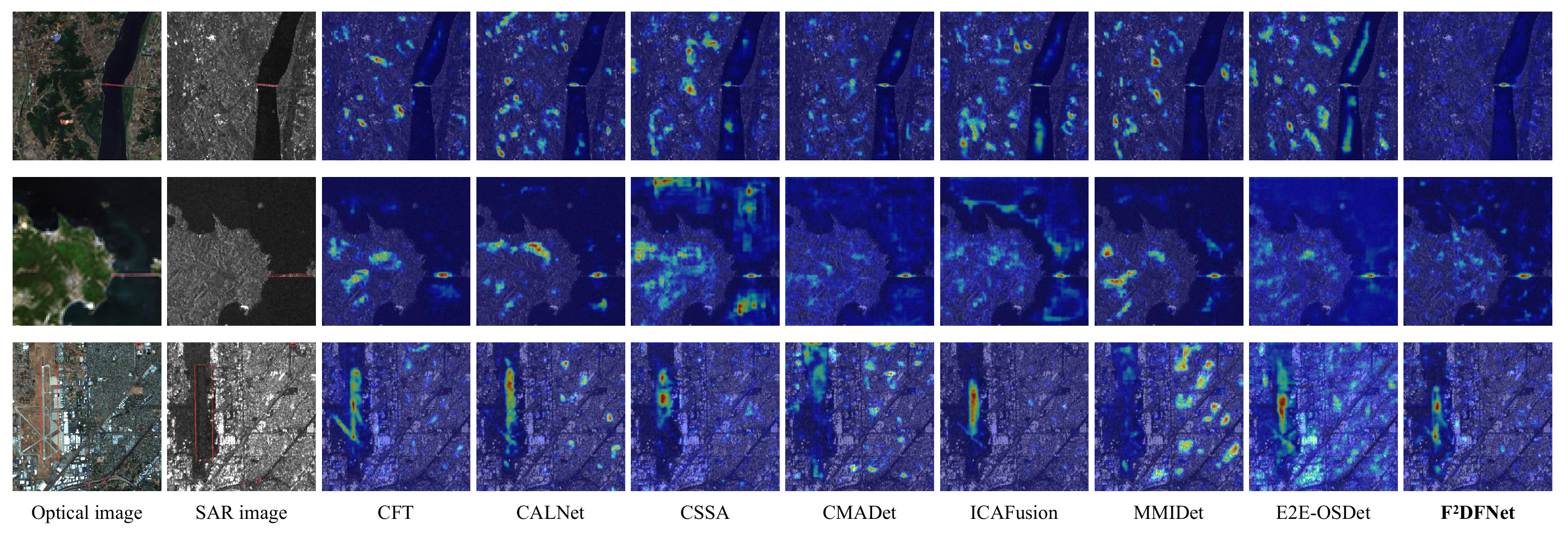}
    \caption{Grad-CAM heatmaps of different multimodal detection methods on three optical--SAR image pairs from the M4-SAR dataset.}
    \label{fig:m4sar_gradcam}
\end{figure*}

In addition to the quantitative comparison, we compare the qualitative detection results of eight multimodal methods on three representative optical--SAR image pairs from the M4-SAR dataset, as shown in Fig.~\ref{fig:m4sar_visualization}. In the first pair, the competing methods exhibit varying degrees of missed detections or incorrect predictions for small objects in a complex scene containing bridges, harbors, and oil tanks. In the second pair depicting an airport scene, several methods produce redundant airport predictions or fail to completely localize intersecting airport instances. In the third pair containing densely distributed wind turbines, most competing methods miss multiple small-scale wind turbines. By contrast, F$^{2}$DFNet correctly identifies the object categories and produces oriented bounding boxes that are closely aligned with the ground-truth annotations across all three scenes. These qualitative results demonstrate the stronger classification and localization capability of F$^{2}$DFNet in complex backgrounds. To further compare the spatial response patterns of different methods, Grad-CAM \cite{selvaraju2017gradcam} heatmaps for three representative optical--SAR image pairs from the M4-SAR dataset are shown in Fig.~\ref{fig:m4sar_gradcam}. F$^{2}$DFNet generally produces
more spatially concentrated responses around the marked target
regions, whereas several competing methods exhibit more
dispersed activations over surrounding areas. This
difference is particularly evident in the third pair,
where the response of F$^{2}$DFNet is concentrated along the elongated target, while some competing methods show additional high-response regions outside the marked area.

\begin{figure*}[!t]
    \centering
    \includegraphics[width=0.95\textwidth]{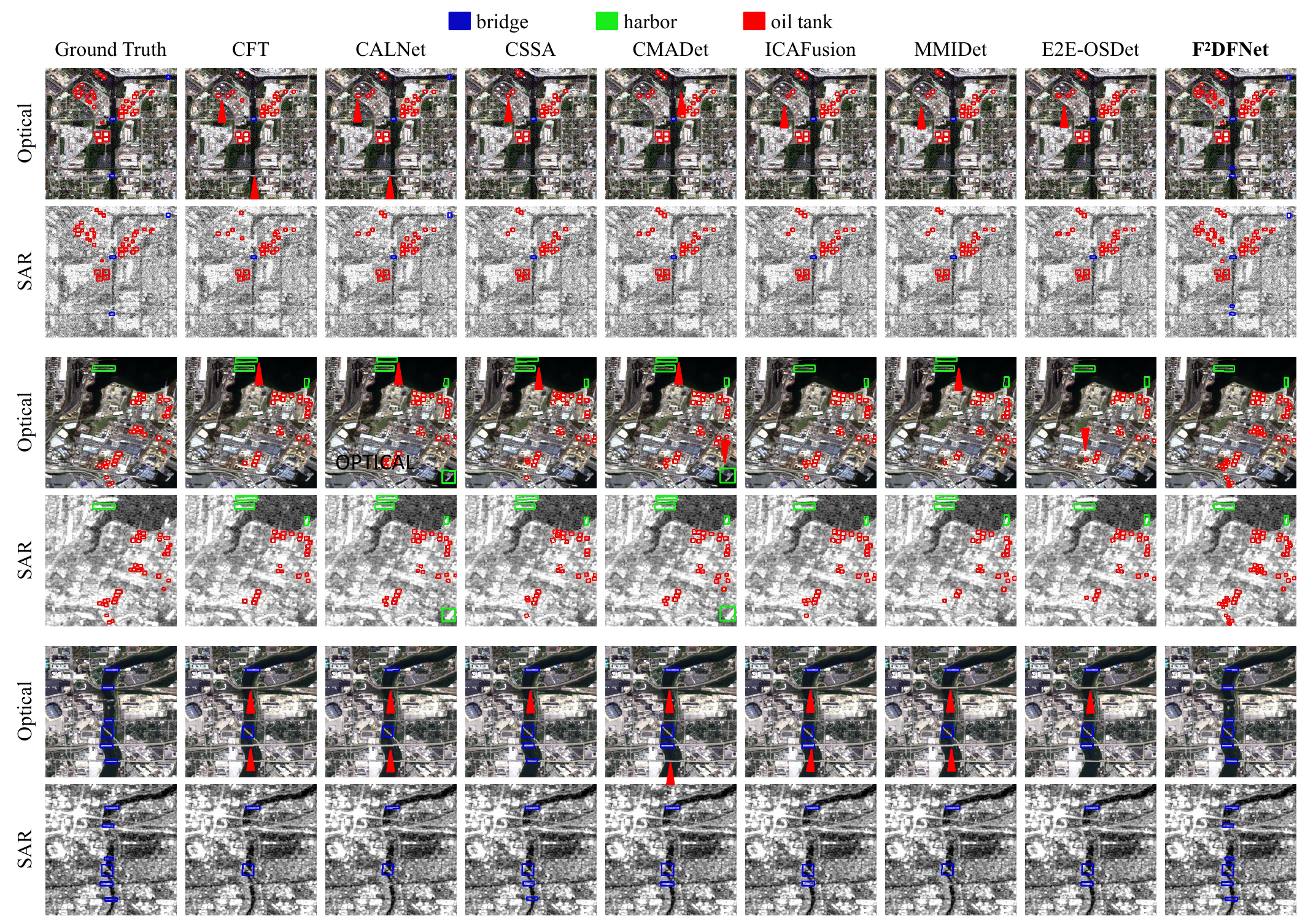}
    \caption{Qualitative comparison of different multimodal detection methods on three optical--SAR image pairs from the OGSOD-1.0 dataset. Red triangles indicate missed detections or false predictions.}
    \label{fig:ogsod1_visualization}
\end{figure*}

\subsubsection{Results on the OGSOD-1.0 Dataset}

Table~\ref{tab:ogsod1_results} presents the detection results on the OGSOD-1.0 dataset. The optical-only YOLO11 baseline obtains an mAP$_{50}$ of 90.8\% and an mAP of 61.5\%, outperforming the SAR-only baseline, which achieves 76.0\% and 47.8\% for the two metrics, respectively. Most multimodal methods further improve the detection performance, demonstrating the benefit of jointly exploiting optical and SAR information. F$^{2}$DFNet produces the best results across all three metrics compared with all other methods.

\begin{table}[!tbp]
    \caption{Quantitative comparison on the OGSOD-1.0 dataset. The best results are highlighted in bold.}
    \label{tab:ogsod1_results}
    \centering
    \footnotesize
    \setlength{\tabcolsep}{2.8pt}
    \renewcommand{\arraystretch}{1.08}
    \begin{tabular}{@{}lccccc@{}}
        \toprule
        Methods & Optical & SAR
        & mAP$_{50}$ (\%) $\uparrow$
        & mAP$_{75}$ (\%) $\uparrow$
        & mAP (\%) $\uparrow$ \\
        \midrule
        YOLO11 \cite{jocher2024yolo11}
        & \checkmark & $\times$ & 90.8 & 66.0 & 61.5 \\

        YOLO11 \cite{jocher2024yolo11}
        & $\times$ & \checkmark & 76.0 & 48.0 & 47.8 \\

        \midrule

        CFT \cite{fang2021cft}
        & \checkmark & \checkmark & 92.9 & 72.1 & 65.3 \\

        CALNet \cite{he2023calnet}
        & \checkmark & \checkmark & 93.5 & 72.9 & 66.3 \\

        CSSA \cite{cao2023cssa}
        & \checkmark & \checkmark & 92.1 & 69.3 & 63.3 \\

        CMADet \cite{song2024cmadet}
        & \checkmark & \checkmark & 91.3 & 67.6 & 62.9 \\

        ICAFusion \cite{shen2024icafusion}
        & \checkmark & \checkmark & 93.5 & 72.7 & 66.1 \\

        MMI-Det \cite{zeng2024mmidet}
        & \checkmark & \checkmark & 93.5 & 73.5 & 66.7 \\

        E2E-OSDet \cite{wang2025m4sar}
        & \checkmark & \checkmark & \underline{93.6} & \underline{74.3} & \underline{67.3} \\

        Ours
        & \checkmark & \checkmark
        & \textbf{97.9} & \textbf{87.4} & \textbf{78.1} \\

        \bottomrule
    \end{tabular}
\end{table}

Fig.~\ref{fig:ogsod1_visualization} presents the qualitative comparison on representative optical--SAR image pairs from the OGSOD-1.0 dataset. As indicated by the red triangles, the compared methods exhibit varying degrees of missed detections and false predictions, particularly in scenes containing densely distributed or small-scale objects. In contrast, F$^{2}$DFNet produces more complete detections and oriented bounding boxes that are closely aligned with the ground-truth annotations. The qualitative results are consistent with the quantitative improvements reported in Table~\ref{tab:ogsod1_results}, further supporting the classification and localization performance of F$^{2}$DFNet.

\begin{figure*}[!t]
    \centering
    \includegraphics[width=0.95\textwidth]{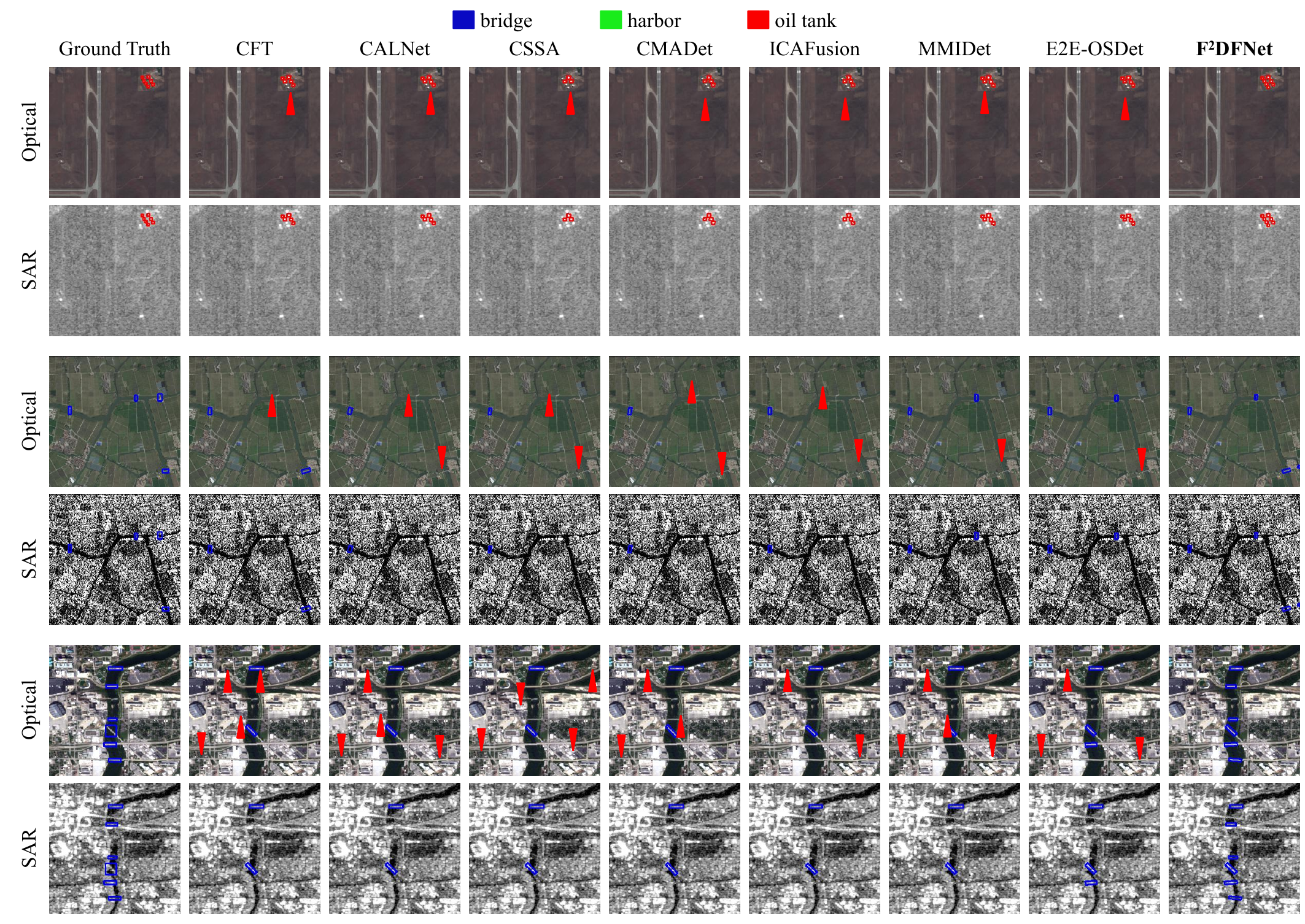}
    \caption{Qualitative comparison of different multimodal detection methods on three optical--SAR image pairs from the OGSOD-2.0 dataset. Red triangles indicate missed detections or false predictions.}
    \label{fig:ogsod2_visualization}
\end{figure*}

\subsubsection{Results on the OGSOD-2.0 Dataset}

Table~\ref{tab:ogsod2_results} reports the quantitative results on the test set of the OGSOD-2.0 dataset. F$^{2}$DFNet achieves an mAP$_{50}$ of 97.4\%, an mAP$_{75}$ of 79.0\%, and an mAP of 70.2\%, outperforming the second-best method, E2E-OSDet, by 4.5, 5.8, and 4.0 percentage points, respectively. F$^{2}$DFNet is also superior to CFT, CALNet, CSSA, CMADet, ICAFusion, MMI-Det, and the optical-only and SAR-only YOLO11 baselines across all three evaluation metrics.

\begin{table}[!tbp]
    \caption{Quantitative comparison on the OGSOD-2.0 dataset. The best results are highlighted in bold.}
    \label{tab:ogsod2_results}
    \centering
    \footnotesize
    \setlength{\tabcolsep}{2.8pt}
    \renewcommand{\arraystretch}{1.08}
    \begin{tabular}{@{}lccccc@{}}
        \toprule
        Methods & Optical & SAR
        & mAP$_{50}$ (\%) $\uparrow$
        & mAP$_{75}$ (\%) $\uparrow$
        & mAP (\%) $\uparrow$ \\
        \midrule
        YOLO11 \cite{jocher2024yolo11}
        & \checkmark & $\times$ & 88.2 & 62.6 & 58.5 \\

        YOLO11 \cite{jocher2024yolo11}
        & $\times$ & \checkmark & 73.8 & 46.2 & 45.9 \\

        \midrule

        CFT \cite{fang2021cft}
        & \checkmark & \checkmark & 91.8 & 69.4 & 63.4 \\

        CALNet \cite{he2023calnet}
        & \checkmark & \checkmark & 91.0 & 68.2 & 62.6 \\

        CSSA \cite{cao2023cssa}
        & \checkmark & \checkmark & 90.1 & 66.0 & 60.8 \\

        CMADet \cite{song2024cmadet}
        & \checkmark & \checkmark & 87.8 & 62.1 & 58.1 \\

        ICAFusion \cite{shen2024icafusion}
        & \checkmark & \checkmark & 91.4 & 69.4 & 63.7 \\

        MMI-Det \cite{zeng2024mmidet}
        & \checkmark & \checkmark & 91.4 & 68.9 & 63.1 \\

        E2E-OSDet \cite{wang2025m4sar}
        & \checkmark & \checkmark & \underline{92.9} & \underline{73.2} & \underline{66.2} \\

        Ours
        & \checkmark & \checkmark
        & \textbf{97.4} & \textbf{79.0} & \textbf{70.2} \\

        \bottomrule
    \end{tabular}
\end{table}

The qualitative results in Fig.~\ref{fig:ogsod2_visualization} further demonstrate the detection performance of F$^{2}$DFNet on the OGSOD-2.0 dataset. Several of the compared methods produce missed detections or false predictions for small-scale and elongated objects, as highlighted by the red triangles. F$^{2}$DFNet yields more complete predictions across the selected scenes and produces oriented bounding boxes that better match the ground-truth annotations.

\subsection{Ablation Study}\label{subsec:ablation}

To evaluate the effectiveness of the proposed DFEM, MF$^{2}$DM, and HF$^{3}$M, we conduct detailed ablation experiments on the M4-SAR dataset. Because HF$^{3}$M operates on the low-frequency and high-frequency representations produced by MF$^{2}$DM, configurations containing HF$^{3}$M are evaluated with MF$^{2}$DM enabled. As shown in Table~\ref{tab:component_ablation}, the baseline directly fuses the features extracted by the dual-stream backbones through element-wise addition. As the proposed modules are incorporated, the detection performance generally improves, and F$^{2}$DFNet achieves the best results across all three metrics.

\begin{table}[!t]
    \caption{Detailed ablation study of DFEM, MF$^{2}$DM, and HF$^{3}$M within F$^{2}$DFNet on the M4-SAR dataset.}
    \label{tab:component_ablation}
    \centering
    \footnotesize
    \setlength{\tabcolsep}{1.5pt}
    \renewcommand{\arraystretch}{1.10}

    \begin{tabular}{ccccccc}
        \toprule
\multirow{2}{*}{DFEM}
& \multirow{2}{*}{MF$^{2}$DM}
& \multirow{2}{*}{HF$^{3}$M}
& $\mathrm{mAP}_{50}$
& $\mathrm{mAP}_{75}$
& $\mathrm{mAP}$
& Params \\
& & &
(\%) $\uparrow$
& (\%) $\uparrow$
& (\%) $\uparrow$
& (M) $\downarrow$ \\
\midrule

        $\times$ & $\times$ & $\times$
        & 89.1
        & 70.6
        & 60.9
        & 14.7 \\

        \checkmark & $\times$ & $\times$
        & 89.5
        & 71.0
        & 61.1
        & 17.2 \\

        $\times$ & \checkmark & $\times$
        & 89.4
        & 71.3
        & 61.2
        & 18.4 \\

        $\times$ & \checkmark & \checkmark
        & 90.1
        & 73.3
        & 62.9
        & 23.0 \\

        \checkmark & \checkmark & $\times$
        & 91.0
        & 76.1
        & 65.2
        & 20.9 \\

        \checkmark & \checkmark & \checkmark
        & \textbf{91.5}
        & \textbf{77.1}
        & \textbf{65.9}
        & 25.4 \\

        \bottomrule
    \end{tabular}
\end{table}

\begin{table}[!t]
    \caption{Ablation of feature construction and fusion strategies in DFEM on the M4-SAR dataset.}
    \label{tab:rcpd_internal}
    \centering
    \footnotesize
    \setlength{\tabcolsep}{4.0pt}
    \renewcommand{\arraystretch}{1.08}
    \begin{tabular}{lccc}
        \toprule
        Strategies & mAP$_{50}$ (\%) $\uparrow$ & mAP$_{75}$ (\%) $\uparrow$ & mAP (\%) $\uparrow$ \\
        \midrule
        Average & 90.9 & 76.4 & 65.6 \\
        Concat & 91.2 & 76.8 & 65.8 \\
        Average + Concat & 91.1 & 75.9 & 65.1 \\
        Ours & \textbf{91.5} & \textbf{77.1} & \textbf{65.9} \\
        \bottomrule
    \end{tabular}
\end{table}

\begin{table}[!t]
    \caption{Comparison of different decomposition strategies within F$^{2}$DFNet on the M4-SAR dataset.}
    \label{tab:dmsfd_internal}
    \centering
    \footnotesize
    \setlength{\tabcolsep}{4.0pt}
    \renewcommand{\arraystretch}{1.08}
    \begin{tabular}{lccc}
        \toprule
        Decomposition strategies & mAP$_{50}$ (\%) $\uparrow$ & mAP$_{75}$ (\%) $\uparrow$ & mAP (\%) $\uparrow$ \\
        \midrule
        FFT & 90.5 & 73.9 & 63.5 \\
        DCT & 90.4 & 72.2 & 62.3 \\
        Haar DWT & 90.0 & 72.1 & 62.0 \\
        Ours & \textbf{91.5} & \textbf{77.1} & \textbf{65.9} \\
        \bottomrule
    \end{tabular}
\end{table}

Furthermore, we investigate two branch-construction strategies and their fusion in DFEM, as shown in Table~\ref{tab:rcpd_internal}. The Average and Concat variants retain only the outputs of the average-feature and concatenation-based branches, respectively. The Average + Concat variant combines the two branch outputs using fixed equal weights, whereas Ours adaptively combines them using the learned reliability weights. Only the construction and fusion strategy of $F_f^{\mathcal{D}}$ are varied, while the differential-feature extraction and subsequent modules remain unchanged. Ours achieves the best results across all three metrics.

Additionally, we compare MF$^{2}$DM with three decomposition strategies based on the fast Fourier transform (FFT), the discrete cosine transform (DCT), and the Haar discrete wavelet transform (Haar DWT), as presented in Table~\ref{tab:dmsfd_internal}, while keeping the HF$^{3}$M module and all other settings unchanged. Table~\ref{tab:dmsfd_internal} shows that MF$^{2}$DM achieves the best results, outperforming the three alternatives by 2.4\%, 3.6\%, and 3.9\% on the mAP metric, respectively. Overall, the proposed decomposition is more effective than the compared decomposition strategies.

\begin{table}[!t]
    \caption{Model complexity composition at an input resolution of $512\times512$ pixels.}
    \label{tab:model_complexity}
    \centering
    \footnotesize
    \setlength{\tabcolsep}{6.2pt}
    \renewcommand{\arraystretch}{1.16}
    \begin{tabular}{lcc}
        \toprule
        Methods & Params (M) $\downarrow$ & FLOPs (G) $\downarrow$ \\
        \midrule
        COMO \cite{liu2026como}             & 22.6  & 24.3 \\
        MHFNet \cite{zhang2026mhfnet}        & 16.1  & 26.7 \\
        CFT \cite{fang2021cft}               & 53.8  & 31.8 \\
        CALNet \cite{he2023calnet}           & 48.2  & 53.4 \\
        CSSA \cite{cao2023cssa}              & 13.5  & 21.4 \\
        CMADet \cite{song2024cmadet}         & 41.5  & 31.8 \\
        ICAFusion \cite{shen2024icafusion}   & 29.0  & 26.7 \\
        MMI-Det \cite{zeng2024mmidet}        & 53.8  & 31.8 \\
        E2E-OSDet \cite{wang2025m4sar}       & 24.7  & 40.7 \\
        \textbf{Ours}               & {25.4} & {73.0} \\
        \bottomrule
    \end{tabular}
\end{table}

\subsection{Model Complexity Analysis}
\label{subsec:complexity}

In addition to detection accuracy, we compare the number of parameters and floating-point operations (FLOPs) of different multimodal methods. As reported in Table~\ref{tab:model_complexity}, F$^{2}$DFNet contains 25.4~M parameters, fewer than those of CFT, CALNet, CMADet, ICAFusion, and MMI-Det. Compared with E2E-OSDet, F$^{2}$DFNet introduces only 0.7~M additional parameters while improving the mAP value by 4.5\%, 10.8\%, and 4.0\% on the M4-SAR, OGSOD-1.0, and OGSOD-2.0 datasets, respectively. Although F$^{2}$DFNet requires the most FLOPs, it achieves the best detection results across all three datasets.

\section{Conclusion}\label{sec:conclusion}

In this paper, a frequency feature decomposition and fusion network with differential feature enhancement (F$^{2}$DFNet) is proposed for optical--SAR oriented object detection, which consists of a differential feature enhancement module (DFEM), a multi-scale frequency feature decomposition module (MF$^{2}$DM), and a hierarchical frequency feature fusion module (HF$^{3}$M). DFEM enhances cross-modal feature representations by extracting differential features from the optical and SAR features. MF$^{2}$DM captures contextual information at different spatial scales and preserves local structural details through inter-level residuals and directional convolutions. HF$^{3}$M adaptively adjusts the contributions of optical and SAR features within different frequency branches and fuses the resulting representations. Extensive experiments on the M4-SAR, OGSOD-1.0, and OGSOD-2.0 datasets demonstrate that F$^{2}$DFNet achieves the best detection performance among the compared methods. Future work will focus on improving the detection performance of small and closely spaced objects and developing more efficient feature decomposition and fusion strategies.

\bibliographystyle{IEEEtran}
\bibliography{reference}

\makeatletter
\renewcommand{\@IEEEBIOskipN}{1.6\baselineskip}
\makeatother
\begin{IEEEbiography}[{\includegraphics[width=0.9in,height=1.2in]{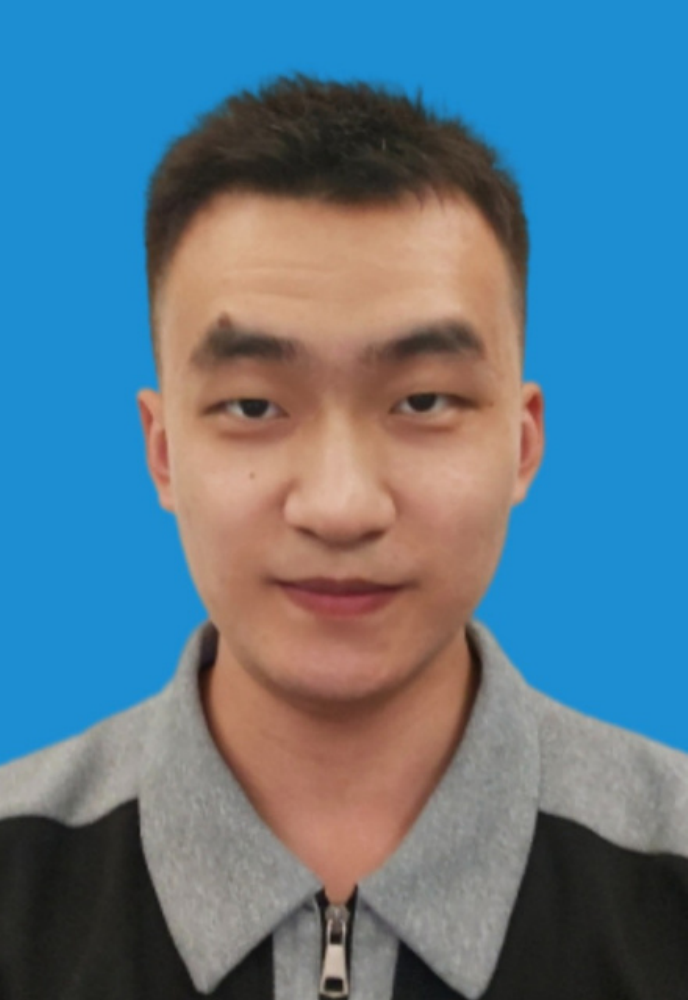}}]{Guohui Zhang}
received the B.S. degree in Information and Computing Science from Taiyuan University of Technology, Taiyuan, China. He is currently pursuing the M.S. degree with the School of Computer Science, Northwestern Polytechnical University, Xi'an, China. His research interests include computer vision and multimodal object detection.
\end{IEEEbiography}

\begin{IEEEbiography}[{\includegraphics[width=0.9in,height=1.2in]{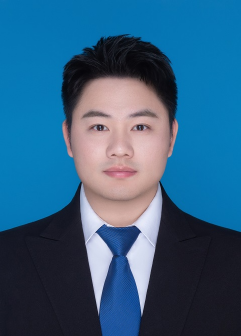}}]{Wencong Wu}
is pursuing the Ph.D. degree at the School of Computer Science, Northwestern Polytechnical University, Xi'an, China. Before, he received the M.S. degree from Yunnan Normal University, Kunming, China, in 2023. His research interests include image restoration and object detection.
\end{IEEEbiography}

\begin{IEEEbiography}[{\includegraphics[width=0.9in,height=1.2in]{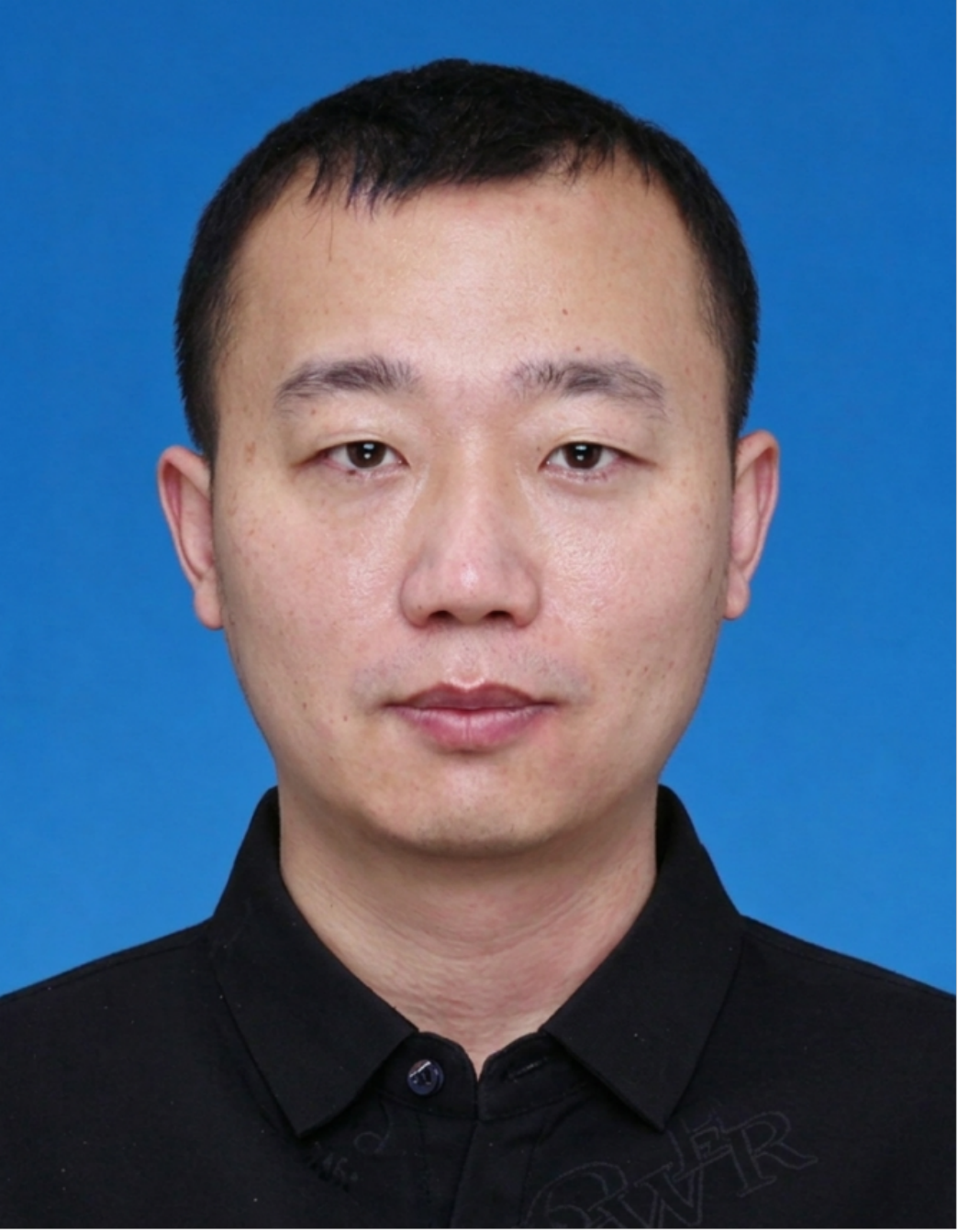}}]{Hengyi Sun}
received the M.E. degree from Northwestern Polytechnical University in 2012.Now he is pursuing a Ph.D. degree at Northwestern Polytechnical University.His current research interests include unmanned aerial vehicle system design, computer vision, and artificial intelligence.
\end{IEEEbiography}

\begin{IEEEbiography}[{\includegraphics[width=0.9in,height=1.2in]{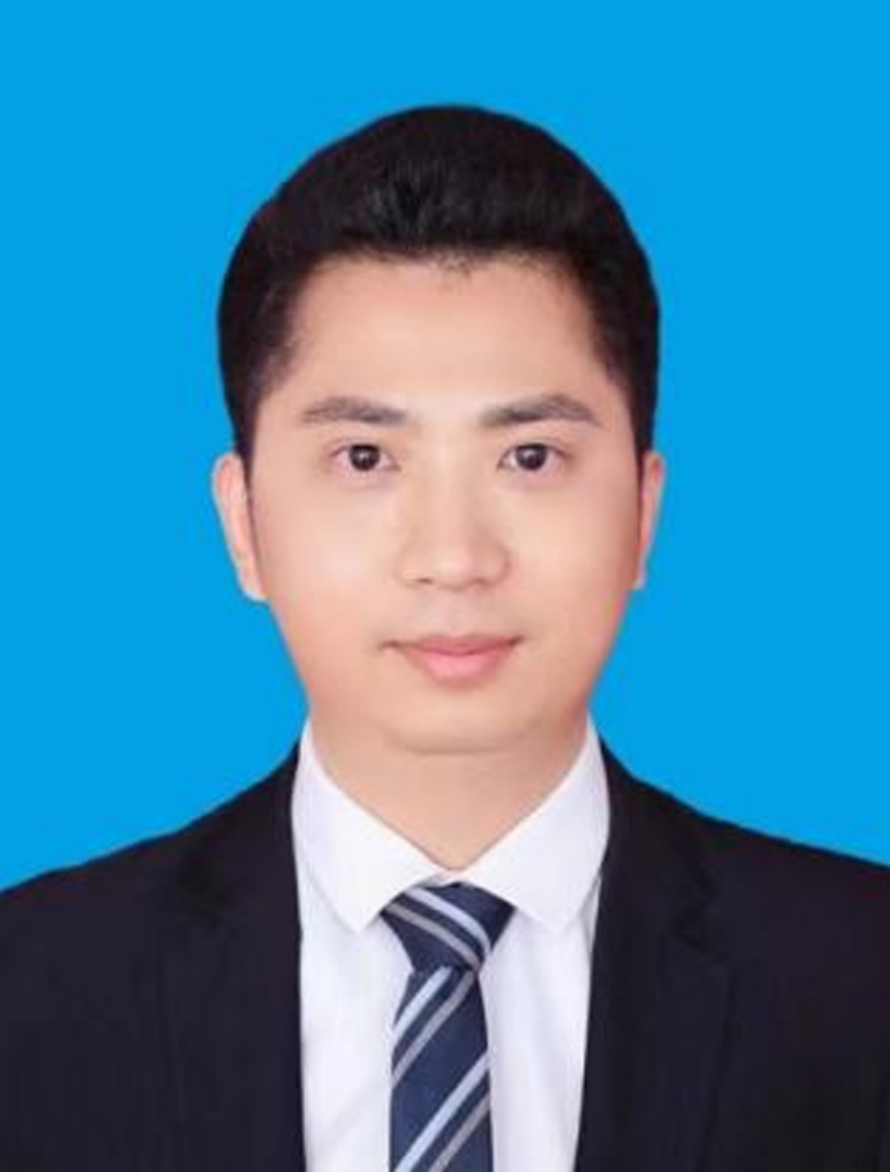}}]{Qingsen Yan}
is a Professor with the School of Computer Science, Northwestern Polytechnical University. He has authored more than 90 papers. He was
a Research Fellow at the Australian Institute for Machine Learning (AIML), The University of Adelaide. He received the Ph.D. degree from Northwestern Polytechnical University, Xi'an, China, in 2019. He was a joint-training Ph.D student in The University of Adelaide in 2018. His research interests include high dynamic range imaging, deep learning, medical image analysis, and computer vision.
\end{IEEEbiography}

\begin{IEEEbiography}[{\includegraphics[width=0.9in,height=1.2in]{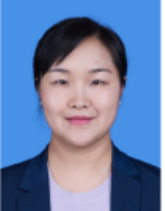}}]{Xiuwei Zhang}
received the B.S., M.S., and Ph.D. degrees from the School of Computer Science, Northwestern Polytechnical University, Xi'an, China, in 2004, 2007, and 2011, respectively. She is currently a Professor with the School of Computer Science, Northwestern Polytechnical University. Her research interests include remote sensing image processing, multimodel image fusion, image registration, and intelligent forecasting.
\end{IEEEbiography}

\end{document}